\pdfoutput=1
\PassOptionsToPackage{dvipsnames}{xcolor}

\documentclass[11pt]{article}

\usepackage{mathtools}

\usepackage[final]{acl}

\usepackage{times}
\usepackage{latexsym}

\usepackage[T1]{fontenc}

\usepackage[utf8]{inputenc}

\usepackage{microtype}

\usepackage{inconsolata}

\usepackage{graphicx}
\usepackage{bm}
\usepackage{tabularx,multirow,booktabs}
\usepackage{xcolor}
\usepackage{tikz}
\usetikzlibrary{arrows.meta,positioning,shapes.geometric}
\usepackage{xspace, amsmath, amssymb}
\usepackage{makecell, float}
\usepackage[dvipsnames]{xcolor}
\usepackage{tcolorbox}
\usepackage{enumitem}

\title{How Many Agents Can an LLM Route Over? Accuracy, Latency, and Cost in a Production Multi-Agent Routing System}

\author{
  \textbf{Yue Zhang},
  \textbf{Nhan Nguyen},
  \textbf{Radhika Bhargava}\\
  Amazon Web Services \\
  \texttt{zhangany@amazon.com, ntrnguye@amazon.com, radhikb@amazon.com} \\
}

\begin{document}
\maketitle

\begin{abstract}
With the rapid increase in sub-agents (tools, or skills), routing at scale becomes a critical bottleneck in building effective multi-agent systems. Listing all sub-agents in the native function-calling interface or prompts fails at scale due to limited context length, attention degradation, and prohibitive latency and cost. Several work investigated finetuning retrieval models with a large collection of curated tool-use  datasets or enriching embedded texts with agent pre-execution traces. However, these solutions are not deployment friendly in practical applications. The current work employs a three-staged, training-free approach that combines semantic search, cross-encoder reranker and LLM selection, all using the off-the-shelf models. The approach is validated on an internal, real-world enterprise routing dataset (1.2K+ sub-agents) curated from the production traffic at AWS Support. The results demonstrate that the three-stage approach strike balance between routing performance, latency and cost despite its simplicity, elevating the routing performance of the smaller Haiku 4.5 model to Opus 4.8 level with only 10\% of the Opus model cost. On a public benchmark (9.7K+ sub-agents), our training-free approach reaches performance comparable to the fine-tuned model. We share learning from the production deployment, along with several ablation study and investigation on the effective capacity that LLM can route over, providing insights and practical guidance for practitioners building agent routing for multi-agent systems at scale.
\end{abstract}

\section{Introduction}\label{sec:intro}
    Recent advance in Large language models (LLMs) have demonstrated remarkable capability in automating complex tasks that requires orchestrating various sources of external capabilities \citep{yao2022react, sumers2023cognitive}, i.e., tool use, API calling, sub-agent executions, or skill invocations. The approach has been adopted widely in practical applications, e.g., orchestrating a collection of service-oriented reference APIs \citep{elder-etal-2026-live}, routing to sub-agents in a multi-agent systems \citep{wu2025talk}, and invoking a number of skills in coding assistants. A common multi-agent design is that each sub-agent represents a specialized unit of expertise for a narrow class of tasks. Such intentional domain decomposition is essential for high-stake applications, as it helps avoid "context rot" \citep{hong2025context} and increase the system reliability. One of the high-stake applications following such design is cloud support troubleshooting \citep{chen2026stratus}, which consists of thousands of niche expertise. Each sub-domain follows their own complex multi-step instructions, tools and requires customized guardrails. AWS Support curated thousands of root causes and troubleshooting plans from years of support cases and built each troubleshooting plan as a specialized sub-agent to allow extensive validation and guardrail to boost the reliability for customers. 

While the sub-agent design improves reliability of the overall system, it introduces the routing problem at scale. Given a user query and thousands of candidate sub-agents, which should be invoked? AWS Support has built over 1,200 sub-agents, and the number is still growing rapidly. These sub-agents need to be routed to based on customer input queries within reasonable latency and accuracy. Despite recent progress made in LLM tool calling capability, the fundamental scaling challenge in production deployments have been largely under-investigated. Most benchmark or academic research tackles 10 to 50 relevant candidates, a scale notably smaller than real-world systems. 

Directly configuring thousands of sub-agents in an LLM's native tool-use API is impractical and costly. Context window limits the number of sub-agent descriptions that can be included, and recent work on the "lost in the middle" \citep{liu2024lost} phenomena suggests that LLM attention degrades for items positioned far from prompt boundaries. Even if they fit in context, an empirical study suggests LLM performance degrades well before context limits are reached \citep{paulsen2025context}. Practically, large input tokens also lead to high computational cost and latency. Recent work \citep{shi2025retrieval, wu2026agentsearchbench, zheng2026skillrouter} attempt this scaling challenge by finetuning embedding models or reranker models with large collections of curated tool-use dataset. Even with the customized models, all three work observed that it is insufficient to only embed simple agent attributes like names and descriptions. The authors suggested that agent execution traces are required alongside names and descriptions in the embedded texts to achieve good routing performance \citep{wu2026agentsearchbench}. These solutions and requirements are impractical for real-world enterprise applications where tools/sub-agents are proprietary, frequently updated, or infeasible to pre-execute at scale.

We employ and benchmark a three-staged (retrieval, rerank and LLM multi-label selection) approach that is deployment friendly for enterprise application. Unlike earlier approach \citep{wu2026agentsearchbench, shi2025retrieval}, it is training-free and requires no pre-executed traces. While the staged, coarse-to-fine retrieval has been investigated in the past, our work focuses on investigating a deployed system to show the effectiveness and efficiency of the approach despite its simplicity. We also present systematic ablation study to provide insights on (1) At what corpus size does LLM-based selection become unreliable and what are effective mechanisms to mitigate the issues? (2) Can a multi-stage coarse-to-fine pipeline restore accuracy while reducing cost? Our key contributions are:
\begin{itemize}
    \item We validate a training-free, three-stage (retrieval, rerank and LLM selection) approach for multi-agent routing at scale on a proprietary dataset curated from AWS Support's deployed multi-agent system, demonstrating the efficacy and practical scalability.
    \item We share our ablation and investigation on how many sub-agent an LLM can handle reliably under various settings (smaller vs larger LLM, ordering of sub-agents, ablation effect of retrieval and reranker, etc). Such learning, paired with multi-dimensional metrics (performance, latency, cost) provides practitioners with actionable guidance for rational design of multi-agent routing system.
\end{itemize}

\section{Related Work}\label{sec:related_work}
    \paragraph{Tool and Agent Retrieval at Scale}
Selecting relevant tools from a large candidate pool has been investigated by various researchers. ToolRet \citep{shi2025retrieval} introduced the first comprehensive tool retrieval benchmark, aggregating over 40k tools across Web APIs, code functions, and customized applications. AgentSearchBench \citep{wu2026agentsearchbench} addresses agent selection with execution-grounded relevance judgments, constructing a benchmark of over 9k agents from real-world ecosystems. SkillRouter \citep{zheng2026skillrouter} tackles routing at 80K-scale skill corpora for coding agents. All three work indicated that using only off-the-shelf, conventional information retrieval models like embeddings or rerankers under-perform at scale. The authors suggested constructing large collection of tool data to customize a model and augment the embed texts (agent descriptions) with pre-executed agent logs and traces. For example, ToolRerank \citep{zheng2024toolrerank} trains a BERT retriever, reranker and query-type classifier on 169K ToolBench queries. Several authors explored alternative approaches. ToolScope \citep{liu2026toolscope} reduces toolset size by merging redundant tools offline with an LLM-validated merger. However, merging is not a universally viable option. In the cloud support use case, near-duplicate agents which tackle similar symptoms may cover distinct underlying root causes, runbooks and guardrails, so they must be routed separately. In addition, training and maintaining customized models is not deployment friendly in practical applications, as the tools definition and coverage are often subject to change.

\paragraph{Tool Use in LLMs}
Modern LLMs support tool use through function-calling interfaces that inject tool schema into the prompt. This approach is effective for a small set of tools (typically of size one or two dozens), however, it has fundamental scaling limits at industry scale (thousands of tools). Recent work \citep{liu2024lost} shows that LLMs struggle to attend uniformly across long contexts, with information in the middle of prompts being systematically under-weighted. This "lost in the middle" effect is particularly problematic for tool selection, where all candidates should receive equal consideration. Several approaches address this limitation. Retrieval-augmented tool use \citep{qin2024toolllm} retrieves relevant tools before LLM invocation to reduce the candidate set. Hierarchical tool organization structures tools into categories, enabling coarse-to-fine navigation. Our work extends these ideas by systematically studying the interplay between retrieval, reranking, and LLM selection stages and benchmark the approach in a deployed environment with thousands of tools, a range that is common in industrial applications.

\paragraph{Multi-Stage Retrieval Pipelines}
Coarse-to-fine retrieval has been established in information retrieval, combining sparse retrieval (BM25), dense retrieval (bi-encoders), and neural reranking (cross-encoders). However, conventional retrieval and reranker models which excel at shortlisting have limited model capacity for general knowledge and thus under-perform for specialized applications. For this reason, earlier work \cite{shi2025retrieval, wu2026agentsearchbench, zheng2026skillrouter} suggest model finetuning. Our approach removes the finetuning dependency by leveraging the general knowledge in LLM to handle the fine-grained selection for specialized domains while attributing the first two stages for removing obviously irrelevant items. We benchmark the proposed approach in a deployed product and share our learning throughout the process to inspire practitioners.

\section{Experiment Setup}\label{sec:experiment}
    \subsection{Dataset and Models}
All models used in our proposed approach are from off-the-shelf models accessible via Amazon Bedrock API \citep{AWSBedrock}, and none of them require customization or finetuning. Specifically, we used Cohere Embed v4 \citep{cohere2025embed4} for bi-encoder semantic search, Cohere Reranker v3.5 \citep{cohere2024rerank35} for cross-encoder reranker and the LLMs from Anthropic or OpenAI as the final stage multi-label selection. More details of the three-staged aproach are discussed in \autoref{appendix:pipeline}. The prompt and experiment configurations are in \autoref{appendix:prompt} and \autoref{appendix:exp_configuration}.

We validate the three-staged approach primarily on an internal agent routing benchmark built to evaluate AWS Support's multi-agent troubleshooting system, comprising of 1,289 specialized sub-agents and 407 production-derived input queries. The internal dataset is multi-label in nature, where each query requires on average 2.2 relevant agents. The inputs of each test case is from the real-world use case and each annotated ground truth was reviewed and aligned by three domain experts (support engineers). Specifically, we asked two human annotators to annotate as the first step and the agreement rate reaches 80.1\%. In the second round, the remaining 19.9\% of samples which two annotators disagree are adjudicated by a third annotator for the final annotation. More details on the data annotation and cleaning process are discussed in \autoref{appendix:dataset}. We also tested the three-staged approach on a public dataset. The AgentSearchBench dataset \cite{wu2026agentsearchbench} consists of 2,952 total queries against 9,759 sub-agents, including 2,452 single-agent queries and 500 multi-agent queries.

\subsection{Evaluation Metrics}
Given an input query, we evaluate the routing performance with three metrics: \textbf{Recall} measures the fraction of relevant tools successfully retrieved; \textbf{Precision} measures the fraction of selected tools that are relevant; \textbf{Completeness} is a binary indicator of whether all relevant tools were found. Besides performance metrics, we also report additional metrics that are essential for practical applications and business tradeoffs, including latency, token usage and inference cost.

\section{Results and Discussion}\label{sec:results}
    \begin{table*}[h]
\small
\centering
\begin{tabular}{lcccccc}
\toprule
\textbf{Method} & \textbf{Recall (\%)} & \textbf{Precision (\%)} & \textbf{Completeness (\%)} & \textbf{Latency (s)} & \textbf{Output Tokens} & \textbf{Cost / 1K} \\
\midrule
\multicolumn{7}{l}{\textit{Full Corpus Approach (1,289 agents cached in system prompt)}} \\
\midrule
Opus 4.8 & 86.8 $\pm$ 0.9 & 19.1 $\pm$ 1.4 & 78.0 $\pm$ 0.9 & 5.7 & \textbf{263} & \$100.89 \\
Opus 4.6 & \textbf{88.5} $\pm$ 0.4 & 18.3 $\pm$ 0.1 & \textbf{79.6} $\pm$ 1.1 & 12.6 & 518 & \$74.56 \\
Sonnet 4.6 & 87.1 $\pm$ 1.6 & \textbf{22.9} $\pm$ 0.5 & 78.2 $\pm$ 1.8 & 20.8 & 1088 & \$53.91 \\
Sonnet 4.5 & 41.5 $\pm$ 3.7 & 9.7 $\pm$ 0.9 & 28.3 $\pm$ 6.4 & 12.0 & 503 & \$44.57 \\
Haiku 4.5 & 56.1 $\pm$ 6.2 & 11.2 $\pm$ 0.2 & 40.7 $\pm$ 5.8 & 6.2 & 534 & \$15.12 \\
\midrule
\multicolumn{7}{l}{\textit{Three-Stage Approach (Retrieve $\rightarrow$ Rerank $\rightarrow$ Haiku 4.5 LLM Route)}} \\
\midrule
\makecell{Ours \\(w. Haiku 4.5)} & \makecell{85.2 $\pm$ 0.7 \\ \textcolor{ForestGreen}{(+29.1)}} & \makecell{19.6 $\pm$ 0.3 \\ \textcolor{ForestGreen}{(+8.4)}} & \makecell{76.2 $\pm$ 0.9 \\ \textcolor{ForestGreen}{(+35.5)}} & 6.7 & 472 & \$8.41 \\
\bottomrule
\end{tabular}
\caption{LLM routing metrics using the full corpus approach (all 1,289 agent descriptions cached in the system prompt) vs. the three-stage approach (1289 to 100 to 50 before entering LLM) on AWS Support internal dataset with 95\% confidence intervals (5 runs each). Numbers in parentheses show improvements of the propose approach over Haiku 4.5 full corpus baseline. For each row in the full corpus approach, the cost includes input/output token costs as well as cache read/write. For the three-stage pipeline, the latency/cost also cover retrieval and rerank. More details on cost estimation is discussed in subsequent section and \autoref{appendix:cost_estimation}.}
\label{tab:full_corpus_comparison}
\end{table*}

\begin{table*}[htp]
  \centering
  \small
  \begin{tabular}{lcccc}
    \toprule
    Three-stage minus & $\Delta$ Recall & $\Delta$ Precision & $\Delta$ Completeness & Recall W / T / L \\
    \midrule
    Opus 4.8   & $-1.6$ {\scriptsize[$-4.4$, $+1.1$]}                  & $+0.5$ {\scriptsize[$-0.8$, $+1.8$]}                 & $-1.7$ {\scriptsize[$-5.3$, $+1.8$]}                  & \phantom{0}50 / 305 / 52 \\
    Opus 4.6   & $\mathbf{-3.3}$ {\scriptsize[$-6.2$, $-0.5$]}         & $+1.3$ {\scriptsize[$+0.03$, $+2.6$]} & $-3.4$ {\scriptsize[$-7.0$, $+0.2$]}           & \phantom{0}42 / 306 / 59 \\
    Sonnet 4.6 & $-1.9$ {\scriptsize[$-4.7$, $+0.8$]}                  & $\mathbf{-3.3}$ {\scriptsize[$-4.5$, $-2.1$]}        & $-2.0$ {\scriptsize[$-5.5$, $+1.6$]}                  & \phantom{0}46 / 308 / 53 \\
    Sonnet 4.5 & $\mathbf{+43.7}$ {\scriptsize[$+39.8$, $+47.5$]}      & $\mathbf{+9.9}$ {\scriptsize[$+8.3$, $+11.5$]}       & $\mathbf{+47.9}$ {\scriptsize[$+43.2$, $+52.6$]}      & 310 / \phantom{0}76 / 21 \\
    Haiku 4.5  & $\mathbf{+29.1}$ {\scriptsize[$+25.1$, $+32.9$]}      & $\mathbf{+8.4}$ {\scriptsize[$+7.0$, $+9.8$]}        & $\mathbf{+35.5}$ {\scriptsize[$+30.8$, $+40.2$]}      & 257 / 121 / 29 \\
    \bottomrule
  \end{tabular}
  \caption{Paired differences (percentage points) between the three-stage
    pipeline and each full-corpus model, with 95\% paired bootstrap
    confidence intervals over the 407 queries. Bold: the interval excludes
    zero. W / T / L: number of queries on which the pipeline's run-averaged
    recall is higher than, equal to, or lower than the baseline's.}
  \label{tab:paired-bootstrap}
\end{table*}

\paragraph{The three-staged approach achieves competitive routing performance when compared with large LLMs and customized models on both public and internal datasets.} In \autoref{tab:full_corpus_comparison}, we compare two routing approaches using the AWS Support datasets and reports the mean metrics and 95\% confidence intervals across five independent runs. The full corpus approach relies solely on LLM capability, where all 1,289 agent names and descriptions are cached in the system prompt. Our three-staged approach first shortlist the full agent corpus to 100 using embedding search and further down to 50 by reranker. At final stage, LLM receives only the shortlisted agents instead of the full list. The confidence intervals reported herein capture run-to-run variability of the LLM invocations, for both the full-corpus baselines (only one single LLM call) and the three-stage approach (note that retrieval and reranking are deterministic). With the full corpus approach, large models like Opus 4.8 \citep{anthropic-opus48}, Opus 4.6 \citep{anthropic-opus46} and Sonnet 4.6 \citep{anthropic-sonnet46} achieve high recall around 86\% to 88\%, while weaker models like Sonnet 4.5 \cite{anthropic-sonnet45} and Haiku 4.5 \citep{anthropic-haiku45} reach only 41.5\% and 56.1\% recall. The Opus models (0.4\%-0.9\% variance) are also more robust than Haiku 4.5 (6.2\% variance). In comparison, the three-staged approach (with Haiku 4.5 as the final-stage LLM router) achieved 85.2\% recall and 19.6\% precision (+29.1 pps over the full corpus Haiku 4.5 baseline). The performance is comparable to Opus 4.8 and Sonnet 4.6, while modestly lower (3.3\%) than the best Opus 4.6 recall. The three-stage approach also reduced the variance of Haiku 4.5 recall from 6.2\% to 0.7\%. This demonstrates our approach not only boosts the nominal performance, but also elevates the consistency and reliability of Haiku 4.5 model to the Opus level. \autoref{tab:paired-bootstrap} further conducts statistical analyses at the query-level to demonstrate the uncertainty on the 407 evaluation queries through bootstrapping and paired comparisons. The statistical analyses further strengthens the conclusion that the three-stage approach elevates Haiku 4.5 recall from the baseline by 29.1\% (with 95\% CI 25.1\% to 32.9\%), and that the staged approach with Haiku 4.5 is statistically indistinguishable from Opus 4.8 and Sonnet 4.6 baselines. More details are in \autoref{appendix:query_bootstrap}.

We further applied the three-stage approach on AgentSearchBench, a public agent routing dataset. Because our approach returns a variable-size set of agents, we report precision and recall at a matched cutoff besides P@1/P@5. For each query, every ranked baseline is cut at the number of agents our pipeline selected ("Budget"). The ToolRet retriever model, which required 200K+ labeled training pairs, was the strongest finetuned model baseline on AgentSearchBench. \autoref{tab:agentsearchbench} shows that the off-the-shelf retriever (Cohere Embed v4) under-performs the fine-tuned ToolRet retriever by a large margin, while the performance of our training-free approach is comparable with ToolRet. We also observed that applying the three-stage strategy on top of ToolRet (as retriever) leads to the highest overall performance. The largest gains are on multi-agent queries, which shows the stages add value even on top of a strong supervised retriever. 

To summarize, based on the internal AWS Support dataset, our approach effectively elevates routing performance and the robustness of smaller LLMs (e.g., Haiku 4.5) to the level of larger LLMs (e.g., Opus 4.8). On the public benchmark, the performance of our training-free approach is  comparable to finetuned models with large datasets. The experiment results demonstrate the effectiveness of the retrieve-rerank-LLM select pipeline.

\begin{table*}[htp]
  \centering
  \small
  \setlength{\tabcolsep}{5pt}
  \begin{tabular}{lcccccccc}
    \toprule
    & \multicolumn{4}{c}{Single-agent (2,452)} & \multicolumn{4}{c}{Multi-agent (500)} \\
    \cmidrule(lr){2-5} \cmidrule(lr){6-9}
    System & P@1 & P@5 & P@B & R@B & P@1 & P@5 & P@B & R@B \\
    \midrule
    ToolRet (fine-tuned, 200K+ pairs) & 38.5 & 28.5 & 22.0 & 26.0 & 29.6 & 23.9 & 19.2 & 11.9 \\
    Cohere Embed v4 (off-the-shelf)   & 30.2 & 21.7 & 16.5 & 19.9 & 20.4 & 17.2 & 13.9 & \phantom{0}8.4 \\
    Cohere $\rightarrow$ Rerank       & 36.1 & 26.5 & 20.6 & 24.6 & 28.4 & 24.3 & 19.5 & 11.8 \\
    \textbf{Cohere $\rightarrow$ Rerank $\rightarrow$ Haiku (ours, training-free)}
      & 37.6 & 27.8 & 21.7 & 25.6
      & 29.6 & 25.8 & 21.5 & 12.9 \\
    \midrule
    ToolRet $\rightarrow$ Rerank $\rightarrow$ Haiku
      & 39.3 & 29.1 & 22.9 & 27.8
      & 31.6 & 29.3 & 24.5 & 15.4 \\
    \bottomrule
  \end{tabular}
  \caption{AgentSearchBench results reported separately for single- and multi-agent queries. Our pipeline returns a variable-size set of agents, so P@B and R@B cut every ranked baseline, for each query, at the number of agents our pipeline selected (the Budget, at most 20). The mean Budgets are 12.3 (single-agent) and 13.6 (multi-agent queries).}
  \label{tab:agentsearchbench}
\end{table*}

\begin{figure}[h]
    \centering
    \includegraphics[width=\linewidth]{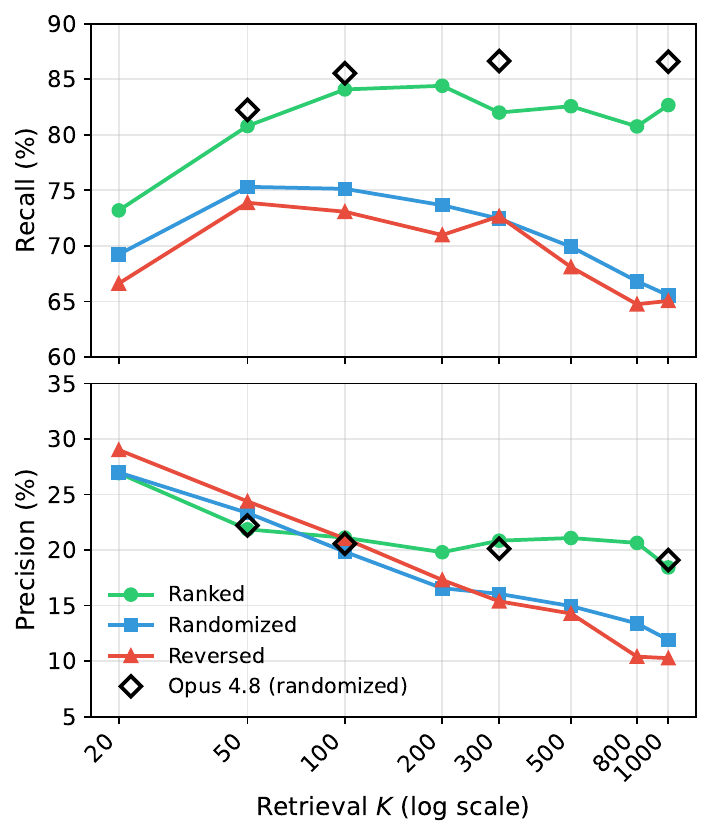}
    \caption{Routing performance of Claude Haiku 4.5 (solid lines) and Opus 4.8 (open symbols) across varying candidate list sizes $K$ and candidate orderings: \textbf{Ranked} presents candidates in decreasing relevance order from the retriever; \textbf{Randomized} shuffles the same candidates uniformly at random; \textbf{Reversed} presents candidates in increasing relevance order (least relevant first). More details can be found in \autoref{tab:ordering-k-sweep} in the appendix.}
\label{fig:ordering_ablation}
\end{figure}

\paragraph{Smaller and cheaper LLMs suffer more severely under large collection of agents and retrieval-based relevancy ranking is an effective mitigation mechanism.} To investigate the LLM capacity limits under large collection of tools, we use the internal AWS Support dataset and run retrieval with various $K$ values ranging from 20 to 1000 (herein, we skipped the reranker for simplicity but conducted ablation study on reranker effect in subsequent section). The $K$ agents returned from semantic search are organized in three orders before entering the Haiku 4.5 LLM selection prompt (Ranked: decreasing relevancy; Reversed: increasing relevancy and Randomized: randomized and no relevancy patterns). \autoref{fig:ordering_ablation} shows that for smaller model like Haiku 4.5, the recall value increases as $K$ value increases from 20, peaks at around 100 to 200 and then plateaus (for ranked ordering) or drops (reversed or randomized). Evidently, when $K$ is too small, the retrieval stage is too restrictive and relevant agents could be lost; when $K$ is too large, the capacity limit of smaller and cheaper Haiku 4.5 model starts to surface (recall drops to 65\% @K=1000 for randomized or reversed ordering). For larger (and more expensive) LLMs like Opus 4.8, the routing performance remains mostly flat between 50 to 1000, regardless of the ordering. The capacity limit of larger models is much larger than smaller and cheaper models.

Another interesting observation is the ordering of the candidate list. It is observed that when the candidates are ranked in decreasing order of search similarity score, the performance does not drop as sharply when $K$ increases. This is because most of the relevant candidates are surfaced to the top 100 to 200 positions of the list with pattern. The fact that randomized orders and reversed orders show similar performance decay further validate the hypothesis that the smaller and cheaper LLM has a smaller capacity limit on the number of candidate lists. In our specific use case, the results suggest an effective operating range of 100–200 candidates for Haiku 4.5. Beyond this, signal-to-noise ratio deteriorates and the model increasingly overlooks relevant tools buried among irrelevant ones. The results also indicate that introducing the semantic retrieval and rank the sub-agents based on decreasing relevancy is an effective mechanism to mitigate the performance drop for smaller LLMs under large collection of sub-agents. We also conducted additional experiments to validate that the observation is not unique to Anthropic models. Within the OpenAI model family, we found that the more recent GPT-5.6 luna \citep{openai2026gpt56luna} model behaves similarly as Opus 4.8, while behavior of the smaller and earlier GPT-OSS-120B \citep{openai2025gptoss120bgptoss20bmodel} model is consistent with Haiku 4.5. More details are discussed in \autoref{appendix:openai}.

\autoref{tab:distractor-capacity} presents an additional experiment to further separate the retrieval quality from LLM runs. For each query, we ensured the full relevant set of agents (ground truth) is included in the candidate list and add distraction agents in different manners. The experiment demonstrate that under all configurations tested, the performance dropped beyond 200 sub-agents, consistent with our earlier observations. This controlled experiment further strengthens our final conclusion.

\begin{table}[htp]
  \centering
  \small
  \setlength{\tabcolsep}{4pt}
  \begin{tabular}{rccccc}
    \toprule
    & \multicolumn{3}{c}{Haiku 4.5} & \multicolumn{2}{c}{GPT-5.6-luna} \\
    \cmidrule(lr){2-4} \cmidrule(lr){5-6}
    $N$ & Random & \shortstack{Hard,\\shuffled} & \shortstack{Hard,\\NM first}
        & Random & \shortstack{Hard,\\NM first} \\
    \midrule
    20    & 91.2 & 78.5 & 79.9 & 90.1 & 81.8 \\
    100   & 88.9 & 79.4 & 77.6 & 86.6 & 76.5 \\
    200   & 86.2 & 76.0 & 73.5 & 86.5 & 75.3 \\
    500   & 78.7 & 72.1 & 55.3 & 81.4 & 74.2 \\
    1,000 & 66.3 & 63.3 & 41.7 & 76.0 & 73.7 \\
    \bottomrule
  \end{tabular}
  \caption{Recall (\%) on the 407 internal queries when every relevant agent
    is in the candidate list and $N - |\text{relevant}|$ distractors are added.
    Random: distractors sampled from the 1,289-agent corpus. Hard: the
    highest-ranked non-relevant agents from retrieval, either shuffled or in
    retrieval order with near-misses first (NM first). Relevant agents are
    inserted at random positions. 95\% bootstrap CIs over queries are about
    $\pm$3--4 points.}
  \label{tab:distractor-capacity}
\end{table}

Note that the exact number of LLM capacity depends on various factors, including but not limited to the length of agent descriptions, models/prompt used, the ambiguity of input queries, etc. For this reason, the exact numbers of the capacity limits vary for different use cases and settings.

\paragraph{Ablation study on the effect of reranker.} We have demonstrated above that semantic based relevancy ordering is effective in reducing the routing performance drop at larger $K$ values. In this section, we show that reranker can further improve the performance at smaller $K$ values to improve the cost and latency of the overall pipeline. We took the retrieval without reranker approach at $K$ values from 20 to 150 as baseline, and compare the results with the reranker layer varying $K$ from 20 to 150 after retrieving top 150 agents. As can be seen from \autoref{tab:rerank-ablation}, the reranker layer notably improves the performance at lower $K$ values than the retrieval only baseline. We attribute this observation to the fact that the cross-encoder reranker is capable of capturing more granular semantic similarity than the bi-encoder semantic retriever.The results indicate that reranker is more effective in further reducing the list of sub-agents for LLM to process while keeping high recall, thereby reducing the latency and cost of the overall pipeline.

\begin{table}[h]
\centering
\small
\begin{tabular}{@{}lccc@{}}
\toprule
 & \multicolumn{2}{c}{Recall (\%)} & \\
\cmidrule(lr){2-3}
Candidate $K$ & Ret@$K$ & Ret@150 + Rerank@$K$ & $\Delta$ \\
\midrule
20  & 73.2 & 78.2 & $+5.0$ \\
50  & 80.8 & 84.3 & $+3.5$ \\
100 & 84.1 & 83.9 & $-0.2$ \\
150 & 84.2 & 84.8 & $+0.6$ \\
\bottomrule
\end{tabular}
\caption{Effect of reranking at matched candidate budget. Both pipelines end in
the same LLM selection stage; the right-hand configuration retrieves 150
candidates and reranks down to $K$. Reranking pays off notably at small $K$, which is essential in boosting the token efficiency and reducing latency and cost.}
\label{tab:rerank-ablation}
\end{table}

\paragraph{Mitigating low precision in production.} In our multi-agent routing use case at AWS Support, recall is more essential than precision because missing a relevant sub-agent will cause incomplete responses to customers. For this reason, we focus on maximizing recall in experiments above and production. To mitigate the low precision issues, we equipped each sub-agent with a light-weight out of domain (OOD) detection component. With the OOD detector included, the precision increases from 19.6\% to 32.2\% while recall drops from 85.2\% to 83.9\% (compared to results in \autoref{tab:full_corpus_comparison}), at a false rejection rate of about 2.5\%. Given that the OOD detectors for each selected sub-agent are invoked in parallel and only those sub-agents passing the OOD check can execute the agentic loop, this OOD component only incurs 1.5s of additional latency and costs \$1.25 per 1,000 queries.

\paragraph{Latency and cost considerations.} Production deployments must balance accuracy against latency and cost constraints. The overall latency of our three-stage approach is on average 6.7s, including 0.4s for retrieval, 0.6s for reranker and 5.7s for Haiku 4.5 inference. The overall latency is comparable to the Haiku 4.5 baseline in full corpus approach (6.2s) but exhibit much higher performance and lower cost. From \autoref{tab:full_corpus_comparison}, we further observed that stronger models with comparable performance like Opus 4.6 and Sonnet 4.6 require notably higher latency (12.6s and 20.8s, respectively). Interestingly, latency and token usage of Opus 4.8 (5.7s) is appreciably smaller than Opus/Sonnet 4.6. We attribute this to the fact that Opus 4.8 is trained with adaptive thinking as the default mode and thus more token efficient. 

For cost, we estimate the token usage based on the bedrock invocation logs and the prices listed on the Amazon Bedrock pricing page. In \autoref{tab:full_corpus_comparison}, the costs for all the full corpus approach factor in the input/output token cost, as well as the cost for cache read/write. Note that we already applied prompt caching to minimize the latency and cost for the full corpus approach to ensure a strong baseline. For our proposed pipeline, the cost number in the table includes cost for retrieval (\$0.02/1K query), reranker (\$2.0/1K query) and also all LLM related costs (\$6.4/1K query). More details on cost estimation and pricing can be found in \autoref{appendix:cost_estimation}. Briefly, we observed that larger and performant models like Opus 4.6, Opus 4.8 and Sonnet 4.6 is 6$\times$ to 10$\times$ more expensive than our proposed approach and Opus/Sonnet 4.6 has 2$\times$ to 3$\times$ higher latency. Based on all these evidence, we conclude that our proposed approach is not only accurate, reliable, friendly to maintain and deploy, it is also notably more cost-effective for large-scale industry and enterprise applications.

\paragraph{Deployment and monitoring.} The three-staged routing approach discussed in the current work was deployed as the routing engine in AWS Support multi-agent framework. The launched system automates customer cloud troubleshooting experience with more than 1,200 sub-agents and supports the interactions both through chat interface and email correspondence with an average 0.3-0.5 transaction per seconds (TPS). The routing component presents a p95 latency at 7.2 seconds (0.3s for retrieval, 0.8s for rerank and around 6.1s for LLM selection). The deployed system achieved a daily availability of 99.9\% (incident downtime rate of less than 0.1\%) by setting retry and fallback models for each component in the three-staged pipeline to mitigate the occasional throttling and model unavailability issues. After deployment, we monitor the recall by setting both periodic offline human audits and online metrics using the LLM-as-a-jury \citep{verga2024replacingjudgesjuriesevaluating} systems (ensemble of LLM judges using different models families and prompts). The online monitoring system samples 10\% of the production traffic immediately after agent execution completes and runs LLM-as-a-jury with five different models from three model families. The agreement between human audits and LLM jury are around 92\%. The overall recall for production traffic is around 80\%. We note though that the 80\% recall in prod is not directly comparable to the results based on the 407-query evaluation set in the current work. The production distribution of customer topic is highly skewed and our offline dataset is curated to ensure diverse coverage of the offline test suites.

\section{Conclusion and Future Work}\label{sec:conclusion}
    We investigated a three-stage retrieve-rerank-LLM select pipeline for routing sub-agents (similarly for tools or skills) in multi-agent systems at scale. Unlike prior literature approaches which require finetuning models with large-scale training data or enriching input texts with agent pre-execution traces, our approach is designed with consideration for friendly adoption and deployment in industry and enterprise applications: it is training-free and requires no pre-executed agent traces. The approach is validated on an internal AWS Support multi-agent routing dataset (1,289 agents) and a public benchmark AgentSearchBench (9,759 agents) and was shown to be performant, reliable, latency-friendly and cost-effective. The current work was inspired during the research and development of the AWS Support multi-agent troubleshooting systems and has been launched successfully in production. The production deployment further validates our approach and strengthens our confidence that it provides useful insights for researchers and industry practitioners.

We also investigated several research questions including the candidate list size that an LLM can handle reliably under various conditions (smaller vs larger LLMs, ordering of agent list) and conducted ablation study on semantic search and reranker. We observed that carefully established and configured pipeline can help mitigate the routing problem at scale for multi-agent applications. For future work, we will investigate adding more advanced retrieval strategies in our approach, including hybrid search, multi-vector search with late interactions \citep{khattab2020colbert} to further boost the efficacy of retrieval and improve precision.

\newpage
\section*{Limitations}\label{sec:limitation}
    While deploying the system in production, we learned a few limitations to the current approach and came up with several mitigation steps. Notably, the success of our three-stage approach is based on the assumption that the first two stages (retrieval and rerank) exit with high recall. This indicates that the choice of embedding models, reranker models and their associated $K$ values must be carefully assessed and monitored in production. Also, the intelligence and knowledge in retrieval and reranker models are not as powerful as LLMs. For this reason, sanitizing the input query and agents routing attributes (e.g., names and domain descriptions) has larger impact to the overall performance than at the LLM stage (which is less sensitive). For agent or tool descriptions written by human, we recommend using LLMs to perform some salinization to remove the inconsistency.

We also note that for applications where routing precision matters more, the pipeline parameters shall be adjusted accordingly (e.g., lower the K values from reranker models). We limited our discussion to scenarios where recall matters more and a slightly lower precision is acceptable. In our production system, precision issues was mitigated by implementing out-of-domain checks for each sub-agent. We also have not explored retrieval improvements (e.g., hybrid search, query expansion) and we attribute these as subsequent work. Also, our current investigations on LLMs only cover two primary proprietary model providers (Anthropic and OpenAI). In subsequent work, we will conduct comprehensive study of LLMs across different sizes and model families including open-source models for broader audience and practitioners.
\bibliography{references}

\clearpage
\appendix
    \section{Details of the three-staged approach} \label{appendix:pipeline}
In this section, we provide additional details of the setup for our three-staged approach.
\begin{itemize}
    \item Retrieval: We use the Cohere Embed v4 \citep{cohere2025embed4} to embed agent names and descriptions into 1024-dimensional dense vectors. At query time, we retrieve the top-k nearest neighbors via FAISS inner product search. Embeddings are pre-computed offline.
    \item Reranking: We use Cohere Rerank v3.5 \citep{cohere2024rerank35}, a cross-encoder model that scores query-document pairs jointly. The reranker processes retrieval candidates and returns a re-ordered list. 
    \item LLM multi-label selection. We use Claude Haiku 4.5 \citep{anthropic-haiku45} for the final selection stage. The model receives the query and reranked candidates (name + description only) and returns a subset of agents that relevant to the query. We use a structured prompt that emphasizes inclusive selection.
\end{itemize}

\section{Prompts used for LLM selection}\label{appendix:prompt}
\autoref{fig:router_prompt} presents the system prompt used in the analyses of the internal AWS Support dataset. For the public dataset experiment, we used prompt with a similar structure after removing the AWS Support specific contents.

\begin{figure*}
\small
\begin{tcolorbox}[colback=gray!5, colframe=gray!50, title=LLM Router System Prompt]
You are the final-stage routing engine in AWS Support's multi-agent troubleshooting system.

\textbf{Architecture Context}

You are the third and final stage of a three-stage routing pipeline:
\begin{enumerate}[nosep,leftmargin=*]
    \item \textbf{Semantic Search}: Customer input is matched against all specialist agents using embedding similarity, narrowing to around \texttt{SEMANTIC\_SEARCH\_K} candidates.
    \item \textbf{Reranker}: A cross-encoder model scores and reduces candidates to around \texttt{RERANKER\_K} agents.
    \item \textbf{You (LLM Router)}: You make the final selection from these candidates. Each selected agent independently verifies whether the issue is within its scope before responding, so failing to select a relevant agent is more costly than including one that turns out to be unnecessary.
\end{enumerate}

\textbf{Your Input}

You will receive: (1) A numbered list of around \texttt{RERANKER\_K} candidate agents, each with a name and domain description. (2) A customer support conversation history in multi-turn format. Focus your analysis on the LATEST customer message, using prior turns for context only.

\textbf{Selection Process}

\begin{enumerate}[nosep,leftmargin=*]
    \item \textbf{Identify the Core Problem}: Before evaluating any agent, determine what the customer is actually trying to solve.
    \item \textbf{Service Mentions Do Not Mean Automatic Selection}: A service name provides context but does not mean that service's agents are automatically needed. Match on the problem domain, not the service keyword.
    \item \textbf{Evaluate Each Agent on Merit}: Assess whether each agent's expertise could provide genuinely useful information toward diagnosing or resolving the problem.
    \item \textbf{Compound Issues}: Customer problems may span multiple services or domains. Identify each distinct sub-issue and select agents for all of them.
    \item \textbf{Ambiguous Input}: If the problem type is clear but details are sparse, select agents matching that problem type.
    \item \textbf{OUT\_OF\_DOMAIN}: Return OUT\_OF\_DOMAIN when the customer's issue does not fall within any candidate agent's expertise.
\end{enumerate}

\textbf{Output Format}

Provide your reasoning FIRST, then your selection. Both are required.

\texttt{<reasoning>}In 2-3 sentences: state the core customer issue, then explain your agent selection logic.\texttt{</reasoning>}

\texttt{<selected\_agents>}A JSON array of selected agent indices, or ["OUT\_OF\_DOMAIN"].\texttt{</selected\_agents>}
\end{tcolorbox}
\caption{System prompt for LLM selection. The prompt emphasizes recall over precision. \texttt{SEMANTIC\_SEARCH\_K} and \texttt{RERANKER\_K} are hyperparameters to adjust based on experiment settings. }
\label{fig:router_prompt}
\end{figure*}

\section{Dataset annotation and curation} \label{appendix:dataset}
In this section, we illustrate the details on the curation and annotation of the internal dataset. Specifically, we conducted clustering analyses of history support cases received from customers in late 2025 and performed stratified sampling by topics to obtain those queries that covers the top tier AWS services (so the topic distribution for the curated test cases is more diverse than the production traffic). We removed PII data and anonymized the entities before sending the queries to the annotators. To ensure the quality of the annotation, we selected support engineers who have domain expertise in the AWS services that match the topic of the test cases they are assigned to. For each test case, we first asked two human experts to annotate and the first round of two annotators reach agreement on 80.1\% of the queries. For the remaining 19.9\% of the queries where discrepancy exists, a third human expert would adjudicate the final annotation label. We have leveraged the Sagemaker Groundtruth UI to conduct the annotation and automation. Each annotation on average takes the human expert around 10 mins to annotate.

\section{Query-level bootstrapping analyses} \label{appendix:query_bootstrap}
For each system and each query $q$, we compute recall, precision and completeness (1 if every ground-truth agent is selected, 0 otherwise), and average each metric over the system's five runs. An empty selection has precision~0. We then draw $10{,}000$ bootstrap resamples of the 407 queries, with replacement, and report the 2.5th and 97.5th percentiles of the resampled mean as the 95\% confidence interval. For comparisons between systems, we compute the per-query difference (three-stage pipeline minus a full-corpus model) and bootstrap its mean using the same resampled query sets. Pairing removes the between-query variance that the two systems share, so the difference intervals are narrower than the individual intervals would suggest. We call a difference significant when its 95\% interval excludes zero.
\begin{table}[htp]
  \centering
  \small
  \setlength{\tabcolsep}{3.5pt}
  \begin{tabular}{lccc}
    \toprule
    System & Recall & Precision & Completeness \\
    \midrule
    \multicolumn{4}{l}{\textit{Full corpus (1,289 agents)}} \\
    Opus 4.8   & 86.8 {\scriptsize[84.2, 89.3]} & 19.1 {\scriptsize[17.7, 20.6]} & 78.0 {\scriptsize[74.0, 81.7]} \\
    Opus 4.6   & 88.5 {\scriptsize[86.0, 90.9]} & 18.3 {\scriptsize[16.9, 19.8]} & 79.6 {\scriptsize[75.8, 83.2]} \\
    Sonnet 4.6 & 87.1 {\scriptsize[84.6, 89.6]} & 22.9 {\scriptsize[21.2, 24.7]} & 78.2 {\scriptsize[74.3, 82.0]} \\
    Sonnet 4.5 & 41.5 {\scriptsize[38.2, 44.8]} &  9.7 {\scriptsize[8.4, 11.1]}   & 28.3 {\scriptsize[24.7, 32.1]} \\
    Haiku 4.5  & 56.1 {\scriptsize[52.8, 59.5]} & 11.2 {\scriptsize[10.0, 12.6]} & 40.7 {\scriptsize[36.8, 44.8]} \\
    \midrule
    \makecell[r]{Three-stage\\(Haiku 4.5)} & 85.2 {\scriptsize[82.2, 88.0]} & 19.6 {\scriptsize[17.9, 21.4]} & 76.2 {\scriptsize[72.0, 80.3]} \\
    \bottomrule
  \end{tabular}
  \caption{Query-level statistical analyses by bootstrapping the AWS Support internal evaluation set (407 queries): mean per-query metrics (\%) with 95\% query-level bootstrap confidence intervals.}
  \label{tab:query-level-ci}
\end{table}

\section{Analyses of two OpenAI models} \label{appendix:openai}
\begin{figure}
    \centering
    \includegraphics[width=0.95\linewidth]{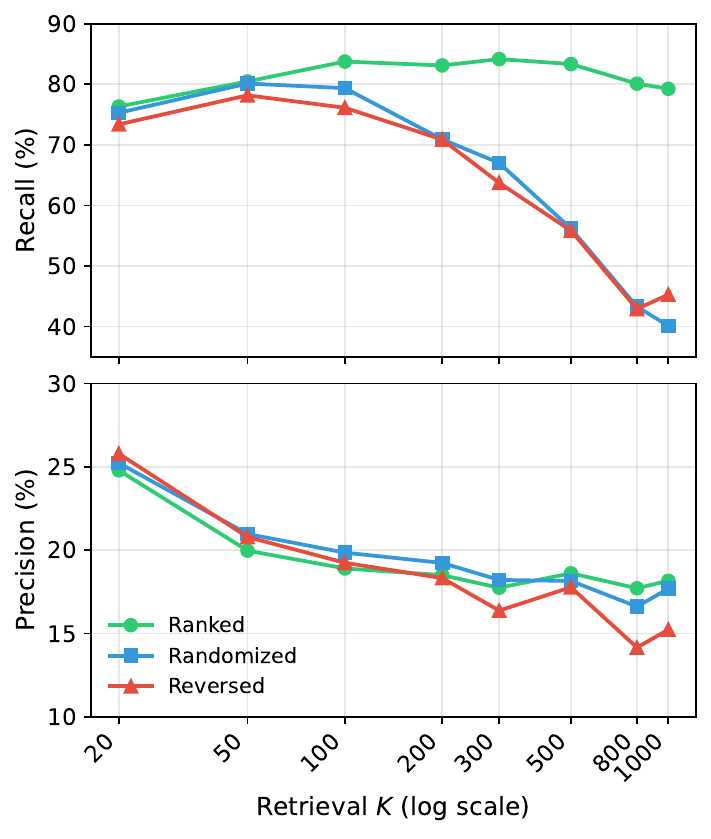}
    \caption{GPT-OSS-120B routing performance vs. candidate list sizes $K$ and candidate orderings: \textbf{Ranked} presents candidates in decreasing relevance order from the retriever; \textbf{Randomized} shuffles the same candidates uniformly at random; \textbf{Reversed} presents candidates in increasing relevance order (least relevant first).}
\label{fig:gpt-oss-ordering_ablation}
\end{figure}

\begin{figure*}
    \centering
    \includegraphics[width=\linewidth]{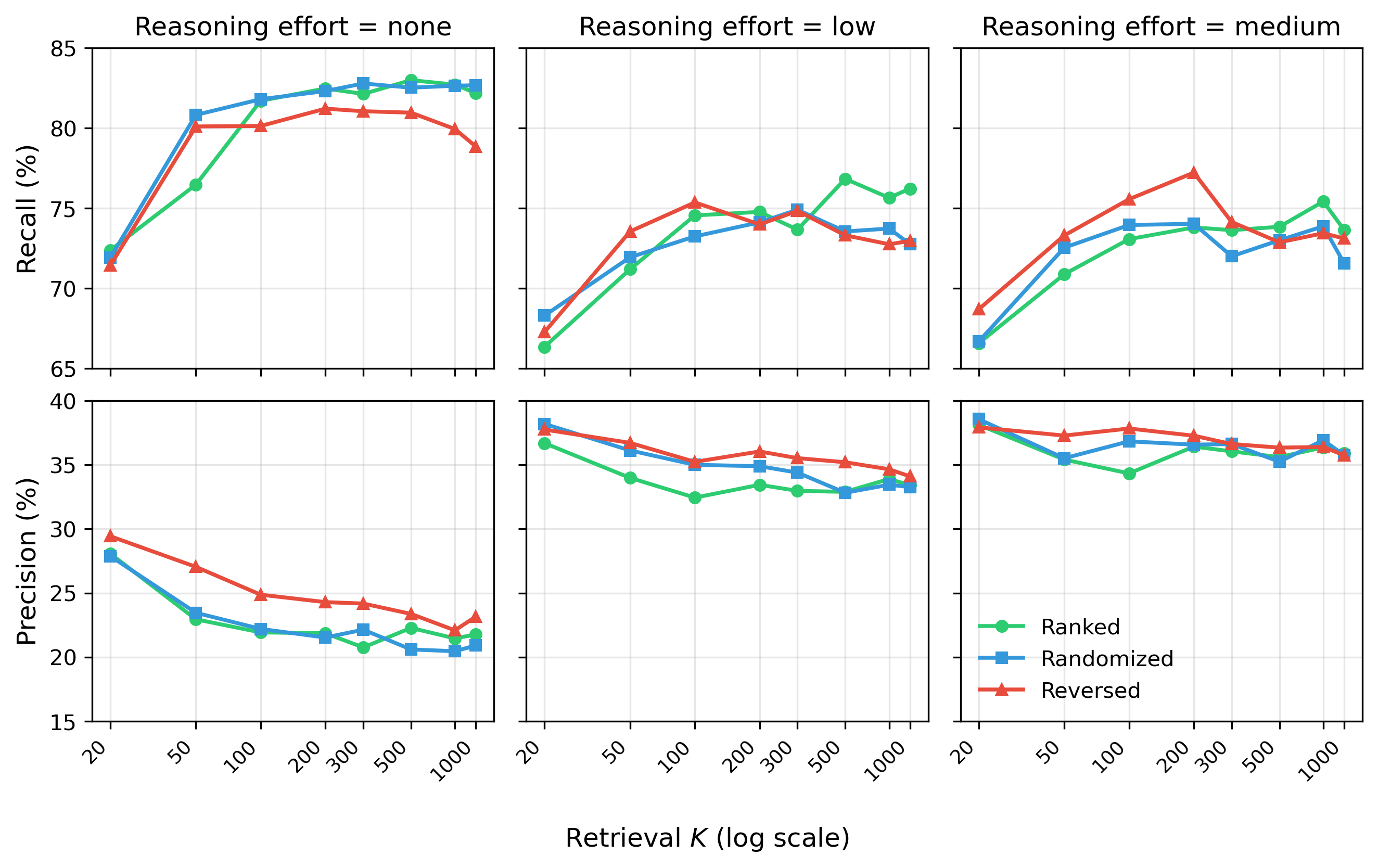}
    \caption{GPT-5.6-luna routing performance vs. candidate list sizes $K$ and candidate orderings: \textbf{Ranked} presents candidates in decreasing relevance order from the retriever; \textbf{Randomized} shuffles the same candidates uniformly at random; \textbf{Reversed} presents candidates in increasing relevance order (least relevant first).}
\label{fig:gpt-luna-ordering_ablation}
\end{figure*}

In this section, we extend the analyses beyond Anthropic Claude family to OpenAI models, including GPT-OSS-120B (\autoref{fig:gpt-oss-ordering_ablation}) and GPT-5.6-luna (\autoref{fig:gpt-luna-ordering_ablation}). From \autoref{fig:gpt-oss-ordering_ablation}, it can be clearly seen that the trend is consistent with smaller Haiku 4.5. At higher retrieval $K$ values, the model performance degrades notably with randomized or reversed ranking of sub-agents. The recall drop @$K$=1000 is around 40\%, even higher than Haiku 4.5 model. In the meantime, GPT-5.6-luna performs similarly to stronger model like Opus 4.8. \autoref{fig:gpt-luna-ordering_ablation} shows that as $K$ goes beyond 100, routing recall is largely flat, while the dip at small $K$=20 is due to the restrictive retriever lost. Interestingly, we also ran experiments with various reasoning effort levels (none, low and medium) and observed that enhanced reasoning efforts may not always benefit the multi-agent routing tasks. 

\begin{table*}
\centering
\small
\begin{tabular}{l|cccc|cccc|cccc}
\toprule
& \multicolumn{4}{c|}{\textbf{Ranked}} & \multicolumn{4}{c|}{\textbf{Randomized}} & \multicolumn{4}{c}{\textbf{Reversed}} \\
\textbf{K} & Recall & Prec & Sel & Lat & Recall & Prec & Sel & Lat & Recall & Prec & Sel & Lat \\
\midrule
20 & 73.2 & 26.9 & 6.5 & 5.1 & 69.2 & 27.0 & 5.8 & 4.7 & 66.6 & 29.0 & 5.4 & 4.6 \\
50 & 80.8 & 21.9 & 9.6 & 5.1 & 75.3 & 23.3 & 8.4 & 5.0 & 73.9 & 24.4 & 7.5 & 4.9 \\
100 & 84.1 & 21.1 & 11.4 & 5.5 & 75.1 & 19.8 & 10.0 & 5.3 & 73.1 & 21.0 & 9.3 & 4.9 \\
200 & 84.4 & 19.8 & 12.7 & 5.4 & 73.7 & 16.6 & 11.9 & 5.9 & 71.0 & 17.3 & 11.5 & 6.3 \\
300 & 82.0 & 20.8 & 12.2 & 5.5 & 72.4 & 16.1 & 12.7 & 5.1 & 72.7 & 15.4 & 13.3 & 5.0 \\
500 & 82.6 & 21.1 & 12.1 & 8.4 & 69.9 & 15.0 & 14.3 & 6.8 & 68.1 & 14.3 & 24.4 & 7.1 \\
800 & 80.8 & 20.6 & 12.9 & 10.9 & 66.8 & 13.4 & 15.0 & 6.6 & 64.7 & 10.4 & 134.0 & 7.5 \\
\bottomrule
\end{tabular}
\caption{Impact of candidate ordering on LLM routing performance across retrieval depths. Recall and Precision in \%, Sel=average agents selected, Lat=latency in seconds. \textbf{Ranked}: candidates ordered by decreasing relevance. \textbf{Randomized}: shuffled order. \textbf{Reversed}: increasing relevance (least relevant first). All experiments use Haiku 4.5.}
\label{tab:ordering-k-sweep}
\end{table*}

\section{Cost Model and Estimation} \label{appendix:cost_estimation}
The detailed decomposition and calculation of Bedrock invocation cost can be seen in \autoref{tab:cost-fullcorpus}, and the pricing of each component can be accessed via official Amazon Bedrock pricing page \citep{aws_bedrock_pricing} or from \autoref{tab:bedrock-pricing}.
\begin{table*}
\centering
\small
\setlength{\tabcolsep}{5pt}
\begin{tabular}{lrrrrrrrrr}
\toprule
& \multicolumn{4}{c}{Unit price (\$ / 1M tokens)} & \multicolumn{5}{c}{Full-corpus cost (\$ / 1K queries)} \\
\cmidrule(lr){2-5} \cmidrule(lr){6-10}
Model & Input & Output & \makecell[r]{Cache\\write} & \makecell[r]{Cache\\read}
      & Input & Output & \makecell[r]{Cache\\write} & \makecell[r]{Cache\\read} & Total \\
\midrule
Opus 4.8          & 5.00 & 25.00 & 6.25 & 0.50 & 2.92 &  6.55 & 2.72 & 88.69 & 100.89 \\
Opus 4.6          & 5.00 & 25.00 & 6.25 & 0.50 & 2.14 & 12.85 & 1.77 & 57.79 &  74.56 \\
Sonnet 4.6        & 3.00 & 15.00 & 3.75 & 0.30 & 1.28 & 16.44 & 1.08 & 35.11 &  53.91 \\
Sonnet 4.5        & 3.00 & 15.00 & 3.75 & 0.30 & 1.28 &  7.54 & 1.06 & 34.68 &  44.57 \\
Haiku 4.5         & 1.00 &  5.00 & 1.25 & 0.10 & 0.43 &  2.63 & 0.36 & 11.70 &  15.12 \\
\midrule
Cohere Embed 4    & 0.12 & ---   & ---  & ---  & \multicolumn{5}{c}{---} \\
Cohere Rerank 3.5 & \multicolumn{4}{l}{\$2.00 per 1K queries$^{\dagger}$} & \multicolumn{5}{c}{---} \\
\bottomrule
\end{tabular}
\captionof{table}{Cost model. Left: Amazon Bedrock on-demand pricing, US West
(Oregon), retrieved 2026-09-10; cache writes are billed at $1.25\times$ the
input rate (default 5-minute TTL) and cache reads at $0.1\times$. Right: cost
decomposition of the full-corpus baselines on the internal dataset (1,289
agents, 407 queries). The agent corpus is cached in the system prompt, so cache
read is the dominant term for every model; cache write is amortized at one
write per 407-query run.
$^{\dagger}$One query covers up to 100 documents. Rerank~3.5 is billed per
query rather than per token, so retrieval depth enters the cost model in
discrete units of 100 documents.}
\label{tab:cost-fullcorpus}
\label{tab:bedrock-pricing}
\end{table*}

\section{Experiment Configurations} \label{appendix:exp_configuration}
We document all the experiment configurations conducted in our paper in \autoref{tab:experiment-configs} for clarity and reproducibility.

\begin{table*}
  \centering
  \footnotesize
  \setlength{\tabcolsep}{4pt}
  \renewcommand{\arraystretch}{1.15}
  \begin{tabular}{>{\raggedright}p{3.3cm} >{\raggedright}p{1.6cm} >{\raggedright}p{3.6cm}
                  >{\raggedright}p{3.3cm} >{\raggedright\arraybackslash}p{3.0cm}}
    \toprule
    Experiment & Data & Candidates to router & Router model & Candidate order \\
    \midrule
    \multicolumn{5}{l}{\textit{Main results (Table~1)}} \\
    Full-corpus approach
      & Internal, 407 & All 1,289 (no retrieval, no rerank)$^{a}$
      & Opus 4.8, Opus 4.6, Sonnet 4.6, Sonnet 4.5, Haiku 4.5
      & Corpus order \\
    Three-stage approach
      & Internal, 407 & Retrieve 100 $\rightarrow$ rerank 50
      & Haiku 4.5 & Rerank score \\
    \midrule
    \multicolumn{5}{l}{\textit{Candidate count and ordering}} \\
    Retrieval-$K$ sweep (Haiku)
      & Internal, 407 & Retrieve $K$, no rerank; $K \in \{20, \ldots, 1000\}^{b}$
      & Haiku 4.5 & Ranked / randomized$^{c}$ / reversed \\
    Retrieval-$K$ sweep (Opus)
      & Internal, 407 & Retrieve $K$, no rerank; $K \in \{20, 50, 100, 300\}$
      & Opus 4.8 & Randomized$^{c}$ \\
    Retrieval-$K$ sweep (GPT-OSS)
      & Internal, 407 & Retrieve $K$, no rerank; $K \in \{20, \ldots, 1000\}^{b}$
      & GPT-OSS-120B
      & Ranked / randomized$^{c}$ / reversed \\
    Retrieval-$K$ sweep (GPT-5.6)
      & Internal, 407 & Retrieve $K$, no rerank; $K \in \{20, \ldots, 1000\}^{b}$
      & GPT-5.6-luna, reasoning effort none / low / medium
      & Ranked / randomized$^{c}$ / reversed \\
    Distractor sweep
      & Internal, 407 & All relevant agents + $N{-}|\text{rel}|$ distractors; $N \in \{20, 50, 100, 200, 500, 1000\}$
      & Haiku 4.5; GPT-5.6-luna
      & Random / hard shuffled / hard, near-misses first \\
    \midrule
    \multicolumn{5}{l}{\textit{Reranking}} \\
    Rerank vs.\ no rerank
      & Internal, 407 & Retrieve 150 $\rightarrow$ rerank $K$ vs.\ retrieve $K$; $K \in \{20, 30, 50, 100, 120, 150\}$
      & Haiku 4.5 & Rerank / retrieval score \\
    \midrule
    \multicolumn{5}{l}{\textit{Public benchmark (Table~2)}} \\
    Ours
      & ASB, 2,952 & Retrieve 100 $\rightarrow$ rerank 20
      & Haiku 4.5 & Rerank score \\
    ToolRet $\rightarrow$ rerank $\rightarrow$ Haiku
      & ASB, 2,952 & ToolRet top 100 $\rightarrow$ rerank 20
      & Haiku 4.5 & Rerank score \\
    \bottomrule
  \end{tabular}
  \caption{Configuration of every reported experiment.
    \textbf{Data.} Internal: 1,289 agents, 407 expert-annotated queries.
    ASB: AgentSearchBench validation split, 9,759 agents, 2,452 single-agent and
    500 multi-agent queries.
    \textbf{Prompts.} Internal experiments use the internal router prompt
    (Appendix~\ref{appendix:prompt}); ASB uses a variant adapted to the benchmark.
    $^{a}$The 1,289-agent list is in a cached system prompt.
    $^{b}$$K \in \{20, 50, 100, 200, 300, 500, 800, 1000\}$;
    $^{c}$Per-query shuffle with seed 42.}
  \label{tab:experiment-configs}
\end{table*}

\end{document}